\documentclass[conference]{IEEEtran}
\IEEEoverridecommandlockouts

\usepackage[switch]{lineno}
\usepackage{cite}
\usepackage{amsmath,amssymb,amsfonts}
\usepackage{algorithmic}
\usepackage{tikz}
\usetikzlibrary{shapes}
\usepackage{graphicx}
\usepackage{textcomp}
\usepackage{xcolor}
\usepackage{todonotes}
\usepackage{siunitx}
\usepackage{booktabs}
\usepackage{multirow}
\usepackage{tablefootnote}
\usepackage{hyperref}

\def\BibTeX{{\rm B\kern-.05em{\sc i\kern-.025em b}\kern-.08em
    T\kern-.1667em\lower.7ex\hbox{E}\kern-.125emX}}

\begin{document}

\title{Where Do My Picojoules Go? \\ Characterizing and Modeling Energy-Optimal SM Settings for Transformer Workloads}

\author{\IEEEauthorblockN{Daniel Barley}
\IEEEauthorblockA{\textit{Hardware and Artificial Intelligence (HAWAII) Lab} \\ 
\textit{Institute of Computer Engineering} \\
\textit{Heidelberg University}\\
Heidelberg, Germany \\
daniel.barley@ziti.uni-heidelberg.de}
\and
\IEEEauthorblockN{Holger Fr\"oning}
\IEEEauthorblockA{\textit{Hardware and Artificial Intelligence (HAWAII) Lab} \\
\textit{Institute of Computer Engineering} \\
\textit{Heidelberg University}\\
Heidelberg, Germany \\
holger.froening@ziti.uni-heidelberg.de}
}

\maketitle

\begin{abstract}
Finding energy-efficient operating points for DVFS-enabled accelerators such as
	GPUs is challenging. Race-to-completion, which maximizes clock frequency to
	minimize runtime before transitioning to a low-power state, is a widely used
	energy-management strategy. While effective for unpredictable workloads, deep
	learning workloads are highly regular and predictable. We investigate the
	energy optimality of race-to-completion for common transformer layers on an
	Ampere-class NVIDIA GPU. We characterize the time–energy trade-off and show
	that maximum frequency minimizes runtime but not energy consumption. Across
	evaluated configurations, the minimum-energy Pareto point reduces energy by a
	median of approximately 16\%, at the cost of a median 16\% runtime increase,
	with substantial variation across layer shapes and sequence lengths.
	Furthermore, a lightweight random-forest model predicts runtime, average
	power, and energy with below 4.2\% MAPE, enabling efficient offline
	exploration of DVFS settings.
\end{abstract}


\section{Introduction}

The rapid growth of deep neural networks (DNNs), and in particular transformer-based language models, has made energy consumption a first-order design constraint in both training and inference. 
Modern data centers already dedicate a substantial fraction of their power budget to GPU-accelerated workloads, and this fraction is expected to increase as model sizes and deployment scales continue to grow. 
At the same time, GPUs offer various knobs---most prominently dynamic voltage and frequency scaling (DVFS)---that enable trading off runtime against energy. 
Prior work has shown that sweeping GPU frequencies typically yields a characteristic "U-shaped" relationship between runtime-normalized energy and clock settings, suggesting the existence of energy-optimal operating points that differ from default performance-oriented configurations~\cite{Mei13HotPower,Maliakel25DVFS}. 

Finding such operating points in practice, however, is challenging. 
Deep learning workloads consist of heterogeneous operations---including dense matrix multiplications, attention mechanisms, and memory-bound tensor transformations---whose sensitivity to DVFS differs across layers and phases of execution. 
As a result, application-level or device-level DVFS choices can be far from optimal for individual kernels or subsets of the computation graph. 
There is thus a need for models that can reason about energy and runtime at a finer granularity, yet remain lightweight enough to support design-space exploration and \emph{what-if} analyses without requiring full end-to-end retraining or exhaustive profiling for each new architecture.

A rich body of work has investigated performance and power modeling for GPUs. 
Early analytical and empirical models focus on kernel-level throughput and power estimation based on instruction counts, memory traffic, and microarchitectural parameters, enabling predictions for individual kernels or small benchmarks~\cite{Guerreiro18HPCA,Guerreiro19TPDS}.
More recent approaches leverage performance counters and machine learning to predict power and runtime for specific applications or for families of benchmarks on a fixed GPU architecture~\cite{taco2021,Ali2023GPUModel}.
In parallel, roofline-style analyses have become a standard tool to reason about attainable performance as a function of arithmetic intensity, and have been extended to incorporate energy and power considerations~\cite{ofenbeck14ispass_roofline}.

Regarding DVFS, several studies have characterized the impact of GPU core and memory frequency scaling on runtime, energy, and energy-delay product, often reporting the aforementioned U-shaped curves and proposing static or semi-static policies to select favorable operating points~\cite{Mei13HotPower,Maliakel25DVFS}. 
These works, however, typically treat applications as monolithic units or operate at the kernel level without explicit awareness of high-level layer configuration.

For deep learning workloads, prior work has examined the energy and power behavior of convolutional networks and, more recently, transformer models, often through end-to-end profiling under different hardware and software configurations~\cite{kakolyris2024_slo_dvfs_llm,patel2024_llm_power_opportunities,Kakolyris25HPCA,Liu25GreenLLM,Wilkins24LLMEnergy,Fernandez23LLMEnergy,Jegham24Env}.
Some authors have proposed cost models based on FLOPs and memory traffic to approximate inference or training energy, sometimes augmented with architecture-specific calibration factors~\cite{9297122}.
A smaller number of studies operate at the level of layer configurations, but they usually target runtime prediction or scheduling rather than energy-aware DVFS.

Despite this progress, several important gaps remain. 
First, most existing GPU power and performance models are defined at the kernel or application level and are tightly coupled to specific benchmarks, architectures, or low-level performance counter interfaces. 
This limits their suitability for efficiently exploring unmeasured operating points of transformer workloads represented through high-level layer parameters.
Second, DVFS studies typically apply uniform frequency settings to an entire application run and lack a mechanism to reason about the benefits of finer-grained, per-layer or per-kernel frequency control, even hypothetically.

Taken together, these limitations motivate a framework that (a) operates at the level of transformer decoder layers, (b) uses high-level layer configuration parameters rather than hardware performance counters, and (c) supports fast exploration of hypothetical DVFS policies, including of whether commonly used strategies such as race-to-completion are in fact energy-optimal.

In terms of contributions, the present work:
\begin{enumerate}
  \item  performs dense SM-frequency sweeps on an NVIDIA Ampere A30 for representative transformer decoder-layer configurations and multiple sequence lengths, quantifying the runtime-energy Pareto trade-off and showing when maximum clocks minimize time but not energy; 
  \item  distills insights from in-depth kernel profiling into simple, practitioner-facing guidance and quantifies typical energy savings versus runtime penalties across configurations; and
  \item  presents a lightweight learned predictor for runtime, average power, and energy from high-level layer configuration parameters and SM frequency, enabling offline what-if exploration of DVFS settings on the measured platform.
\end{enumerate}

While the current instantiation uses a random forest regressor for per-layer prediction, the methodology is designed to be amenable to future extensions with neural predictors and more advanced features, including structural properties of the compute graph.

Accurate and generalizable models of energy and runtime at the level of high-level layer configuration are increasingly important for both practitioners and system designers. 
For practitioners deploying large transformer models, even modest energy savings per inference or per training step can translate into substantial reductions in operational cost and carbon footprint at scale.

From a systems and architecture perspective, layer-level models can inform the design of DVFS policies, runtime schedulers, and even future hardware. 
Understanding when simple additive models suffice and when more detailed modeling is required helps identify opportunities for fine-grained frequency control, specialized units, or improved scheduling strategies. 
By grounding our study in realistic transformer decoder workloads and explicitly linking layer-level predictions to DVFS settings, we aim to provide insights that are directly applicable to current GPU platforms while remaining sufficiently general to inform future accelerator and runtime designs.

 \section{Background and Related Work}\label{sec:bgandrw}

This section reviews GPU microarchitectural features relevant to power and performance, discusses dynamic voltage and frequency scaling (DVFS) and common energy-performance metrics, summarizes prior GPU power and performance models, and outlines the characteristics of transformer decoder workloads that motivate our study.

\subsection{GPU Architecture and DVFS}

Modern GPUs consist of multiple streaming multiprocessors (SMs) connected to a shared on-package memory hierarchy and off-chip DRAM. 
Each SM integrates a large number of SIMD lanes or CUDA cores, specialized functional units (e.g., tensor cores), register files, and small caches or scratchpad memories. 
A global interconnect links the SMs to higher-level caches and DRAM, allowing thousands of hardware threads to be scheduled concurrently in order to hide memory and pipeline latencies.

DVFS is a widely adopted technique to manage the energy efficiency of such processors. It exposes a discrete set of \emph{performance states} (P-states) in which different voltage-frequency pairs are applied to the GPU core (SM) and memory domains. 
Reducing frequency typically allows a proportional or super-linear reduction in dynamic power, at the cost of increased execution time, whereas increasing frequency has the opposite effect~\cite{Mei13HotPower,Ge13ICPP}.
In GPUs, core and memory clocks can often be controlled independently, enabling trade-offs between compute throughput and memory bandwidth.

The relationship between frequency and energy consumption is non-trivial. 
For memory-bound workloads, reducing core frequency may have little effect on execution time but can lower power significantly, improving energy efficiency. 
Conversely, for compute-bound workloads, lowering frequency increases runtime sufficiently that static and leakage components dominate, potentially increasing energy. 
Empirical studies on CPUs and GPUs report characteristic ``U-shaped'' curves when plotting energy as a function of clock frequency, with an intermediate operating point that minimizes energy for a given workload~\cite{Mei13HotPower,Maliakel25DVFS}.
This observation underlies the tension between the commonly used ``race-to-completion'' strategy and more nuanced DVFS policies.

\subsection{Energy, Power, and Performance Metrics}

We use standard definitions for energy, power, and performance metrics. 
Let $t_{\mathrm{tot}}$ denote runtime, $p(t)$ the instantaneous power draw, and $\bar{p}$ the average power over an interval. 
The total energy $e_{\mathrm{tot}}$ consumed by a workload is
\begin{equation}
	e_{\mathrm{tot}} = \int_0^{t_\mathrm{tot}} p(t)\, dt = \bar{p} \cdot t_{\mathrm{tot}}.
\end{equation}
In many DVFS studies, the primary goal is to minimize $e_{\mathrm{tot}}$ for a given workload, subject to performance constraints. 
Alternative compound metrics such as the energy--delay product (EDP, $e_{\mathrm{tot}} \cdot t_{\mathrm{tot}}$) and energy--delay-squared product (ED$^2$P, $e_{\mathrm{tot}} \cdot t_{\mathrm{tot}}^2$) are used to capture trade-offs between energy savings and performance degradation.

For GPU workloads expressed in floating-point operations, it is also common to report achieved performance (e.g., FLOP/s) and arithmetic intensity (operations per byte of memory traffic). 
The roofline model visualizes attainable performance as a function of arithmetic intensity, highlighting bandwidth-bound and compute-bound regimes and providing an intuitive framework for interpreting performance limits~\cite{williams2009_roofline,9297122,ofenbeck14ispass_roofline}.
These models motivate our use of arithmetic intensity and instruction breakdowns when interpreting DVFS behavior.

In this work, we focus on three primary metrics: runtime $t_{\mathrm{tot}}$, average power $\bar{p}$, and total energy $e_{\mathrm{tot}}$, and we study how they vary across DVFS settings for transformer workloads. 
We also consider energy per operation as a normalized measure that facilitate comparisons across model configurations.

\subsection{Transformer Decoder Workloads on GPUs}

Transformer architectures, and in particular decoder-only models such as GPT-style networks, now dominate many natural language processing tasks. 
A transformer decoder layer typically consists of multi-head self-attention followed by a position-wise feedforward network, with residual connections and normalization layers around each block. 
From a GPU perspective, these components map to a mix of large matrix-matrix multiplications, batched matrix-vector operations, softmax and normalization kernels, and elementwise tensor transformations.

The resulting workload exhibits several properties that are relevant for DVFS and energy modeling:
\begin{itemize}
  \item \textbf{Heterogeneous arithmetic intensity.} Matrix multiplications, especially when implemented on tensor cores, are highly compute-bound with high arithmetic intensity, whereas attention score computation, softmax, and normalization can be more memory-bound, especially at long sequence lengths.
  \item \textbf{Diverse instruction mix.} Different parts of the decoder layer stress different GPU pipelines (FMA units, tensor cores, load/store units), leading to varying utilization and power draw across kernels.
  \item \textbf{Repeatable yet configurable structure.} Stacks of identical decoder layers are repeated many times, with configurable hidden sizes, feedforward widths, and numbers of heads. This makes transformer workloads both representative and amenable to parameter sweeps over model size.
\end{itemize}

Recent studies have begun to profile transformer and large language model workloads to understand their performance and energy characteristics, often focusing on inference serving and throughput under service-level objectives~\cite{kakolyris2024_slo_dvfs_llm,patel2024_llm_power_opportunities}. 
However, there is comparatively less work that combines detailed GPU-level characterization with DVFS sweeps and layer-level modeling for training-like decoder workloads. 
Since such workloads are increasingly dominant in data center GPU usage, they form a natural target for a deeper investigation of energy--runtime trade-offs and the potential for fine-grained DVFS control.

In our work, we use transformer decoder layers configured to match GPT-style model dimensions as representative workloads. 
We profile these layers at various DVFS settings, extract layer-level traces and instruction statistics, and use the resulting data to build and evaluate a model that predicts runtime, power, and energy across transformer configurations and frequency settings.

\subsection{LLM-specific Energy and DVFS Studies}

Several recent works study DVFS and energy efficiency specifically for LLM serving.  
Kakolyris et al.\ propose SLO-aware DVFS controllers that adjust GPU frequency at the granularity of decoding iterations and request batches to minimize energy while meeting latency targets, and later extend this with predictive throttling and joint autoscaling of serving instances \cite{kakolyris2024_slo_dvfs_llm,Kakolyris25HPCA}.  
GreenLLM further decomposes LLM inference into prefill and decode phases and applies phase-specific DVFS together with queueing-aware scheduling, reporting substantial energy savings over default GPU policies in production traces \cite{Liu25GreenLLM}.  
These systems treat the serving stack largely as a black box and operate at the request or phase level; in contrast, our work focuses on open-loop characterization of transformer decoder layers and on constructing a layer-level model that predicts runtime, power, and energy across DVFS settings without relying on online telemetry or a particular serving framework.

A second line of work characterizes the energy footprint of LLM inference and builds workload-level models and schedulers.  
Patel et al.\ analyze how batching, model choice, and power capping affect energy in cloud LLM deployments \cite{patel2024_llm_power_opportunities}; Wilkins et al.\ use performance and energy models to design energy-optimal schedulers for heterogeneous CPU-GPU platforms \cite{Wilkins24LLMEnergy}.  
Other studies systematically evaluate the impact of binning, batching, and decoding strategies on energy efficiency \cite{Fernandez23LLMEnergy}, or quantify the environmental footprint of commercial LLM APIs in terms of energy, water, and carbon \cite{Jegham24Env}.  
Maliakel et al.\ empirically investigate DVFS for LLM inference and show that carefully chosen clock settings can reduce energy consumption without violating QoS constraints \cite{Maliakel25DVFS}.  
Relative to these measurement-centric works, our contribution is more micro-architectural: we perform dense frequency sweeps on stacks of GPT-/LLaMA-style decoder layers, explicitly reveal U-shaped energy-frequency curves, and train a layer-level model that can be used to explore fine-grained per-layer DVFS policies.

Finally, our work is related to classical GPU and accelerator DVFS modeling, where analytical or learned models are used to select energy-efficient operating points based on workload characteristics \cite{Ali2023GPUModel,Wang25ASPLOS,Mei13HotPower, Ge13ICPP,
abe2014_gpu_power_characterization,Guerreiro18HPCA,Guerreiro19TPDS}.  
Compared to these approaches, we target modern transformer workloads at the framework-layer level, using only high-level layer features (shapes, data types, attention configuration) rather than hardware performance counters or architecture-specific micro-operations.  
Overall, our results provide a micro-level building block that can complement SLO-aware LLM serving systems and higher-level schedulers by supplying accurate, layer-aware predictions of how energy and performance respond to DVFS choices in transformer decoder workloads.

 \section{Characterization of the Decoder Layer}\label{sec:characterization}

In this section we describe our experimental setup and our findings during the
profiling stage. Running different configurations of the transformer decoder
layer we measure the relationship between the input shape and corresponding
energy consumption, identifying the most important parameters which can guide
practitioners to optimize their applications.

\subsection{Experimental Setup}

To gain an initial insight we perform an in-depth analysis of the transformer
decoder layer's characteristics identifying potential energetic bottlenecks. We
isolate the layers from the well-known
\texttt{transformers}~\cite{wolf-etal-2020-transformers} library by
Hugging Face\footnote{\url{https://github.com/huggingface/transformers}} running
them in typical configurations with regard to hidden dimension
$d_\mathrm{model}$, number of attention heads $n_\mathrm{heads}$, and
feedforward dimension $d_\mathrm{FFN}$, listed in Table~\ref{tab:layer_params}.
We consider sequence lengths starting at $s=128$ because our benchmark targets full-sequence decoder-layer execution, representative of training forward passes and inference prefill. 
We do not attempt to model incremental autoregressive decoding, where the query length is typically one and the key/value context is retained in a growing KV cache. 
The decode regime has qualitatively different matrix shapes, memory behavior, and utilization characteristics and therefore requires a separate experimental setup, which is left for future work.
We use randomly generated inputs with a fixed batch size of \(b=4\) in FP16 and FP32. The input tensor shape is \((b, d_{\textrm{model}}, s)\).

Our target hardware is the NVIDIA A30 Tensor Core GPU\footnote{Third-generation
Tensor Cores at \SI{82}{TFLOPs} TF32 / \SI{165}{TFLOPs} FP16,
\SI{24}{\giga\byte} HBM2 at \SI{933}{\giga\byte\per\second}, \SI{165}{\watt}
TDP, PCIe 4.0 \(\times\) 16 at \SI{64}{\giga\byte\per\second},
\url{https://www.nvidia.com/en-us/data-center/products/a30-gpu/}}. We use
Nsight Compute to analyze the constituting compute kernels and measure power
using the NVIDIA Management Library (NVML). The A30 gives us fine-grained
control over the Streaming Multiprocessor's (SM) clock frequency from
\SI{210}{\mega\hertz} to \SI{1440}{\mega\hertz} in steps of
\SI{15}{\mega\hertz}. The HBM's clock is unfortunately fixed at
\SI{1215}{\mega\hertz}. However, experiments on consumer-grade GPUs suggest
that a lower memory clock will lead to a slowdown and subsequent loss in
energy efficiency due to static and leakage power. When we refer to the clock
in the following we are therefore referring to the SM clock. Note that fixing
clock and power settings requires elevated privileges not granted in cloud
settings.

\begin{table*}
	\centering
	\caption{Tested transformer layer configurations with hidden dimension $d_\mathrm{model}$, number of attention heads $n_\mathrm{heads}$, feedforward dimension $d_\mathrm{FFN}$}\label{tab:layer_params}
		\begin{tabular}{
				l
				r
				r
				r
				S[table-format=1.2e2,round-mode=places,round-precision=2]
				S[table-format=1.2e2,round-mode=places,round-precision=2]
				S[table-format=1.2e2,round-mode=places,round-precision=2]
				S[table-format=1.2e2,round-mode=places,round-precision=2]
				S[table-format=3.1,round-mode=places,round-precision=1]
				S[table-format=3.1,round-mode=places,round-precision=1]
			}
		\toprule
		\multirow{2}{*}{Name} & \multirow{2}{*}{\(d_{\textrm{model}}\)} & \multirow{2}{*}{\(n_{\textrm{heads}}\)} & \multirow{2}{*}{\(d_{\textrm{FFN}}\)} & \multicolumn{2}{c}{Global Memory Traffic [\si{\byte}]} & \multicolumn{2}{c}{FLOPs} & \multicolumn{2}{c}{Intensity [\si{FLOPs\per\byte}]} \\ \cmidrule(lr){5-6} \cmidrule(lr){7-8} \cmidrule(lr){9-10}
		& & & & {\(s=128\)} & {\(s=1024\)} & {\(s=128\)} & {\(s=1024\)} & {\(s=128\)} & {\(s=1024\)} \\
		\midrule
		GPT-3 125M  & 768   & 12 & 3072   & 6.169869e+07 & 1.563728e+09 & 8.169861e+09 & 7.340730e+10 & 132.415476 &  46.943778 \\
		GPT-3 350M  & 1024  & 16 & 4096   & 8.829952e+07 & 2.287760e+09 & 1.449122e+10 & 1.244937e+11 & 164.114357 &  54.417283 \\
		GPT-3 1.3B  & 2048  & 32 & 8192   & 2.466422e+08 & 5.323060e+09 & 6.117925e+10 & 4.550530e+11 & 248.048617 &  85.487107 \\
		GPT-3 6.7B  & 4096  & 32 & 16384  & 7.509725e+08 & 1.452993e+10 & 2.248545e+11 & 1.751249e+12 & 299.417762 & 120.526984 \\
		GPT-3 13B   & 5120  & 40 & 20480  & 1.106080e+09 & 2.585987e+10 & 3.743149e+11 & 2.725845e+12 & 338.415798 & 105.408281 \\
		GPT-3 175B  & 12288 & 96 & 49152  & 5.289173e+09 & 1.523144e+11 & 1.859889e+12 & 1.553575e+13 & 351.640853 & 101.997941 \\
		LLaMA 2 7B  & 4096  & 32 & 11008  & 9.804668e+08 & 8.902375e+09 & 2.203100e+11 & 1.735026e+12 & 224.699126 & 194.894784 \\
		LLaMA 2 13B & 5120  & 40 & 13824  & 1.181827e+09 & 1.494301e+10 & 3.673398e+11 & 2.694250e+12 & 310.823730 & 180.301641 \\
		LLaMA 2 70B & 8192  & 64 & 28672  & 4.729476e+09 & 3.848928e+10 & 1.154259e+12 & 8.125894e+12 & 244.056425 & 211.120945 \\
		Mistral 7B & 4096  & 8  & 14336  & 1.073903e+09 & 8.124300e+09 & 2.657445e+11 & 2.066856e+12 & 247.456789 & 254.404205 \\
		\bottomrule
	\end{tabular}
\end{table*}

To measure the layer's energy consumption it is run in a loop for at least 10
seconds, so a stable power reading is obtained and the runtime's standard
deviation is below 10\% of the nominal value. The actual number of loop
iterations then depends on the runtime of the layer. To avoid startup effects
like lazy initialization or data movements falsifying the runtime and power
readings we additionally run 10 warmup iterations. Given \texttt{nvidia-smi}'s
sample interval of \SI{2.5}{\milli\second} we are not able to measure the
effect of individual compute kernels. However, we are able to get a reliable
average power reading for the whole layer. Runtime is measured using
\texttt{torch.cuda.Event}s. Using the Nsight profile we can determine the
relative time spent on each of the kernels. These values might, however, not be
consistent over different clock frequencies, as Nsight fixes the clocks for
profiling internally.

\subsection{Effective Energy per Operation}\label{sec:effective_energy}

Due to technical limitations it is virtually impossible to precisely measure
the cost of a single floating-point operation in isolation. Most numbers
presented in literature come from simulations~\cite{6757323,isca2021_TPUv4i,10.1145/3361682}.
Even if it was possible, this number would
not be very useful as in real-world workloads they do not happen in isolation.
GPUs contain frequency-invariant power blocks that do not follow the dynamic
switching power of a CMOS gate. Additionally, utilization can be bottlenecked,
which, in combination with system-level losses, leads to an amortized overhead
power.~\cite{taco2019_GPU_idle_power}

Consequently, we report the effective energy per operation which is obtained by
dividing the total energy by the number of floating-point operations. This also
captures the necessary data movement, instruction fetch, scheduling, and
baseline power draw during execution. Additionally, this allows for an easy
comparison among data types and layer and input sizes. Note that even a small
change in energy per operation can have a large effect when the total number of
operations increases by orders of magnitude.

\begin{figure*}[htbp]
	\begin{center}
		\includegraphics[width=\textwidth]{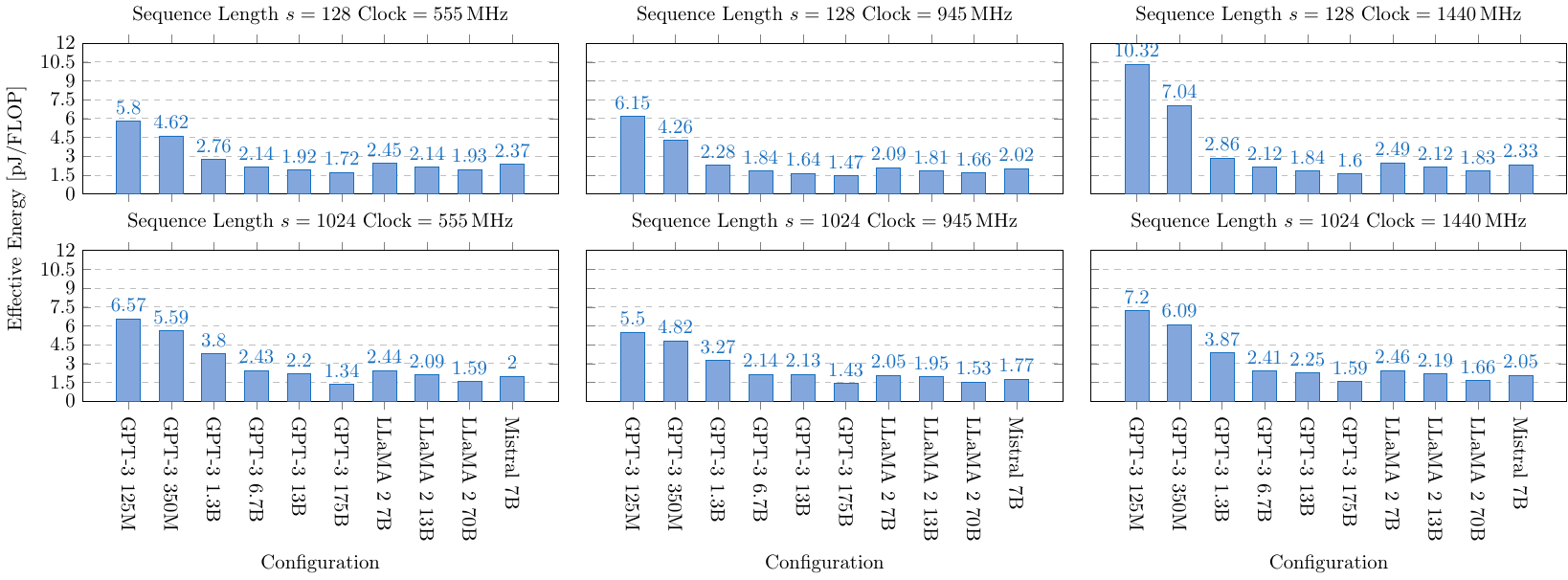}
	\end{center}
	\caption{Effective energy per floating-point operation for various layer
	configurations at different clock frequencies and sequence lengths. Effective
	in the sense that this is not the energy per actual multiply-accumulate at
	the gate level, but rather also includes the necessary data and instruction
	fetches and control flow. Larger layers are more cost-effective than small
	ones, hinting at underutilization. Repeating the experiments shows a standard
	deviation of around \SI{0.1}{\pico\joule} per FLOP.}
	\label{fig:energy_per_op_stats}
\end{figure*}

Figure~\ref{fig:energy_per_op_stats} shows how the effective energy is affected
by layer size, sequence length, and clock frequency. Across all configurations
we observe that larger models offer better efficiency up to a factor of around
5 in the most extreme cases. Interestingly, frequency behaves differently. Both
low and high frequency results in a rise in effective energy for some
configurations. This effect is more pronounced for smaller layers but still
noticeable for larger ones. The effects of changing the sequence length are not
as obvious and depend on the layer configuration. 
The effect of sequence length depends on layer size and composition. For small layers, increasing sequence length can improve utilization and favor higher frequencies. For larger layers, the increasing contribution of attention and element-wise work can shift the energy optimum toward lower frequencies.
The
strongest explanatory factors seem to be arithmetic intensity and absolute number of
FLOPs, which is in line with the "Roofline Model of
Energy"~\cite{ipdps2013_roofline_energy}. If we compare the GPT family models
to LLaMA and Mistral, both of which don't suffer from a decrease in intensity
as steep as GPT's for longer sequences, we observe less of an effect on the
effective energy. 

\begin{figure}[htbp]
	\begin{center}
		\includegraphics[width=\columnwidth]{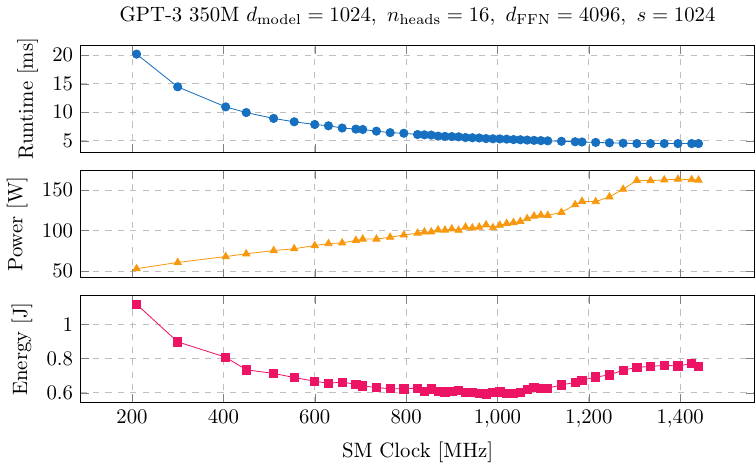}
	\end{center}
	\caption{Typical relationship among runtime, average power draw, and total
	energy consumed by a single decoder layer. Runtime and average power decrease
	and increase respectively for increasing clock speeds until the device approaches its power limit,
	then both saturate. Energy consumption follows a "U"-shape instead with an
	optimum around \SI{950}{\mega\hertz}.}
	\label{fig:power_energy_sweep_llama}
\end{figure}

A more fine-grained frequency sweep for GPT 350M is shown in
Figure~\ref{fig:power_energy_sweep_llama}, where the "U"-shape of the energy
consumption is clearly visible. Power and runtime increase and decrease almost
linearly from \SI{600}{\mega\hertz} onward respectively until they saturate
when TDP (\SI{165}{\watt}) is reached. 
Above approximately \SI{1200}{\mega\hertz}, device power approaches the limit and further increases in the requested SM clock yield little additional runtime improvement.
Below \SI{600}{\mega\hertz} the power
will continue to drop almost linearly. The runtime, however, increases
substantially faster leading to a steep rise in the total energy. In the power
curve we can also observe two distinct kinks at \SI{1000}{\mega\hertz} and
\SI{1200}{\mega\hertz} where the runtime still follows its linear trajectory,
but power grows more quickly leading to an increase in total energy. Because of
these non-linearities in runtime and power towards the extremes we observe a
"U"-shape in the energy, the optimum of which changes drastically with layer
configuration.

\subsection{Comparing Measured Energy with Theoretical Values}\label{sec:theoretical_costs}

Unfortunately energy per operation values are not publicly available for recent
NVIDIA GPUs, but if we compare the effective energy measurements with the
numbers for \SI{7}{\nano\meter} technology reported by
Google~\cite{isca2021_TPUv4i}, which is the same technology as the A30 used in
our experiments, they seem very plausible. The reported cost for an IEEE FP16
addition is \SI{0.16}{\pico\joule} and \SI{0.34}{\pico\joule} for a
multiplication. Assuming a fused multiply-add instruction costs roughly the sum
of its constituents that amounts to \SI{0.5}{\pico\joule}. A 64-bit HBM2 access
costs between \qtyrange[range-units=single]{250}{450}{\pico\joule} which is
equal to
\qtyrange[range-units=single,per-mode=symbol]{31}{56}{\pico\joule\per\byte}.
The GPT 175B layer has an arithmetic intensity of \SI{102}{FLOPs\per\byte}.
Assuming most of the operations are FMA instructions this means
\SI{51}{FMA\per\byte}. We would expect roughly
$\qtyrange[range-units=single]{31}{56}{\pico\joule\per\byte} \div
\SI{51}{FMA\per\byte} = \qtyrange[range-units=single]{0.6}{1.1}{\pico\joule\per
FMA}$ HBM cost. There are \SI{204}{\gibi\byte} of additional L2 (SRAM
\SI{1}{\mega\byte}) traffic at
\SI[per-mode=symbol]{1.75}{\pico\joule\per\byte}~\cite{6757323}. At an intensity of roughly
\SI[per-mode=symbol]{35}{FMA\per\byte} from SRAM it contributes only a
negligible \SI{0.05}{\pico\joule\per FMA}. In total, we expect a lower bound
of: \[ \SI{0.5}{\pico\joule} ~\mathrm{(FMA)} +
\qtyrange[range-units=single]{0.6}{1.1}{\pico\joule} ~\mathrm{(HBM)} \approx
\qtyrange[range-units=single]{1.1}{1.6}{\pico\joule} \] per FMA or
\qtyrange[range-units=single]{0.55}{0.8}{\pico\joule\per FLOP}. 
The most efficient configurations we have measured are of the same order and reasonably close to this lower-bound estimate.
The rest can be attributed to instruction and scheduling
overhead, which we expect to be low as the Tensor Core is a highly regular
structure issuing only one instruction per matrix fragment, which performs 4K
operations and can have \(m,n,k\)-dimensions of \((16 \times 16 \times 16),~
(32 \times 8 \times 16),~ (8 \times 32 \times
16)\)\footnote{\url{https://docs.nvidia.com/cuda/cuda-programming-guide/05-appendices/cpp-language-extensions.html\#element-types-and-matrix-sizes}},
and address calculation.

\subsection{Per-Kernel Analysis}

Building on the results from Section~\ref{sec:effective_energy} where the layer
is observed as an atomic block, this subsection presents an in-depth analysis on
the example of a GPT 6.7B layer. This layer configuration was chosen as it sits
right on the edge of underutilization. For consistency with Nsight tooling we
report a fused multiply add (FMA) as two floating-point operations. The "Tensor
Path" metrics reported by Nsight convert the 4K Tensor Core Warp Matrix
Multiply Accumulate (\texttt{wmma}) instruction to a FLOP equivalent where an
FMA is equivalent to two FLOPs.

\begin{figure}
	\begin{center}
		\includegraphics[width=\columnwidth]{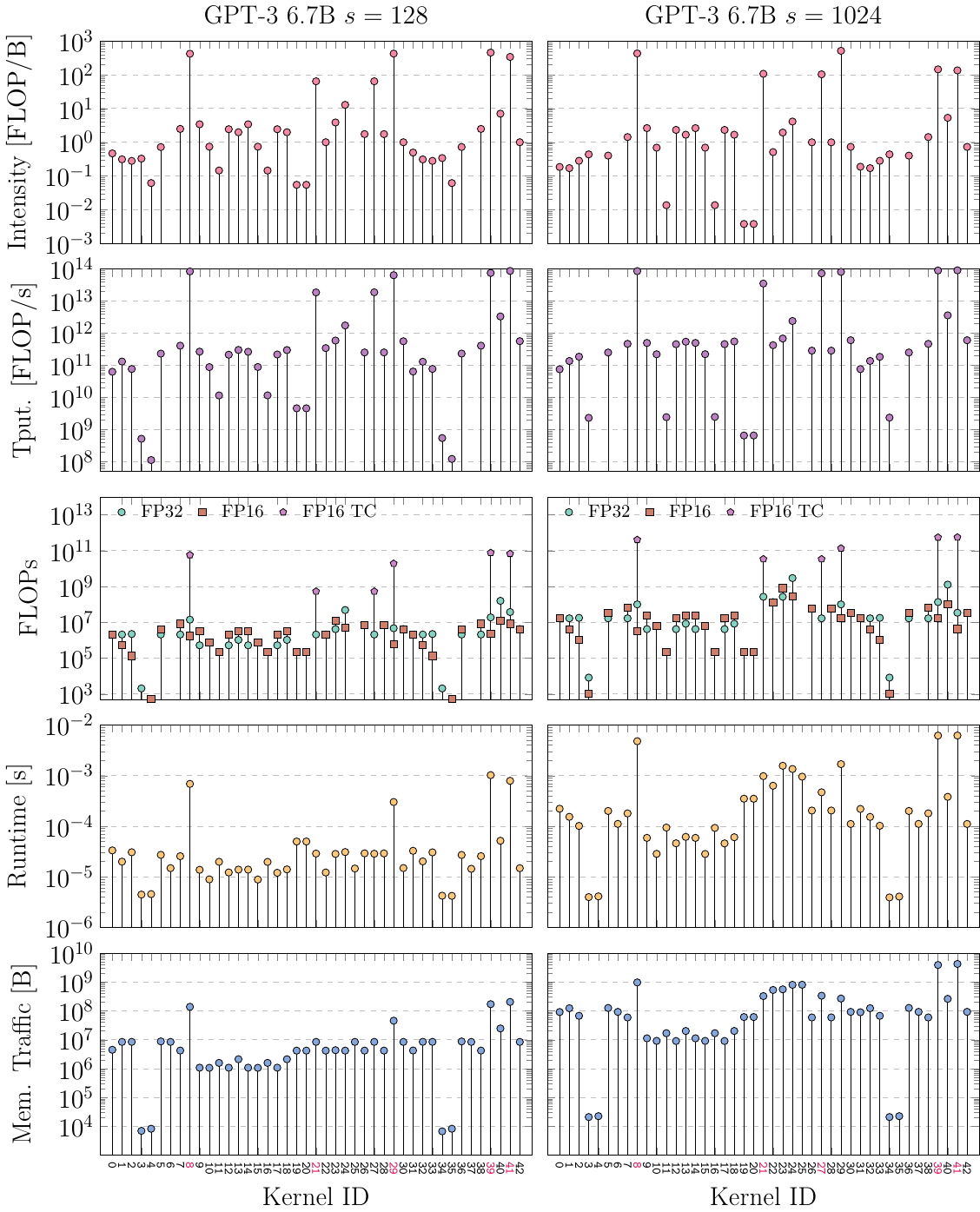}
	\end{center}
	\caption{In-depth per-kernel analysis of a GPT 6.7B layer at short and long
	sequence lengths. For short sequence lengths most time is spent on the
	computationally intensive GEMM kernels while longer sequences cause more
	memory traffic and time spent on element-wise calculations with less
	throughput. GEMM kernel IDs are colored red. Also note that some kernels do
	not perform any floating-point calculations, hence the missing data points in
	the upper graphs.}\label{fig:power_energy_sweep}
\end{figure}

Breaking the \texttt{transformer} layers down into individual kernels reveals
the effects of the input parameters, especially the sequence length.
Figure~\ref{fig:power_energy_sweep} shows the individual CUDA compute kernels
found in a GPT 6.7B layer for long and short sequences \((s=128 ,~ s=1024)\).
The individual kernel names have been truncated due to their excessive lengths.
Most importantly, tensor operations are marked in red while scalar operations
are marked in black.

The overall compute workload is clearly dominated by the Tensor Core
instructions by orders of magnitude. Accumulation
is performed in 32-bit floating-point, however, this only makes up a negligible
fraction. The scalar kernels show a mix of both 32 and 16-bit arithmetic. For
short sequences we also see that both global memory traffic and runtime are
dominated by the tensor operations. Going to longer sequences, however, we see
that, in relation, more time is spent in scalar kernels with much lower
arithmetic intensity and much higher contribution to the global memory traffic.
Meanwhile, the GEMM throughput remains constant.

\subsection{Runtime vs. Energy Trade-Off}

To quantify the possible trade-off between energy and time-to-solution, we first
find all Pareto-optimal settings in the runtime-energy space. There are
settings, especially at the boost clock speed of \SI{1440}{\mega\hertz}, that
result in equivalent runtimes at the cost of significantly higher energy
consumption. Using these settings as a baseline would not be fair. 
For each workload, we identify the Pareto-optimal frequency settings in runtime-energy space. We then compare the minimum-energy Pareto point against the minimum-runtime Pareto point. This avoids using high-frequency settings that consume more energy without providing a measurable runtime benefit as the performance baseline.
This should result in a much fairer comparison.
Figure~\ref{fig:Pareto} shows the energy consumed per layer against the
achieved runtime at different clock speeds. For most layers we observe a sharp
"V"-shape, meaning that if the clock is set too low the energy consumption
rises quickly due to static power consumption. For larger layers like GPT 175B
and LLaMA 70B we see the "V" softening to a "U"-shape, meaning we have a larger
margin for an energy-optimal clock setting. In most cases we can lower the
energy requirement by 10 to 20\% while increasing the runtime by roughly the
same amount, as shown in Table~\ref{tab:pareto}.

\newcommand{\trianglemark}{\raisebox{0pt}{\tikz{\node[draw,scale=0.4,regular polygon,regular polygon sides=3,rotate=0,fill=black,](){};}}}
\begin{figure}[htbp]
	\begin{center}
		\includegraphics[width=\columnwidth]{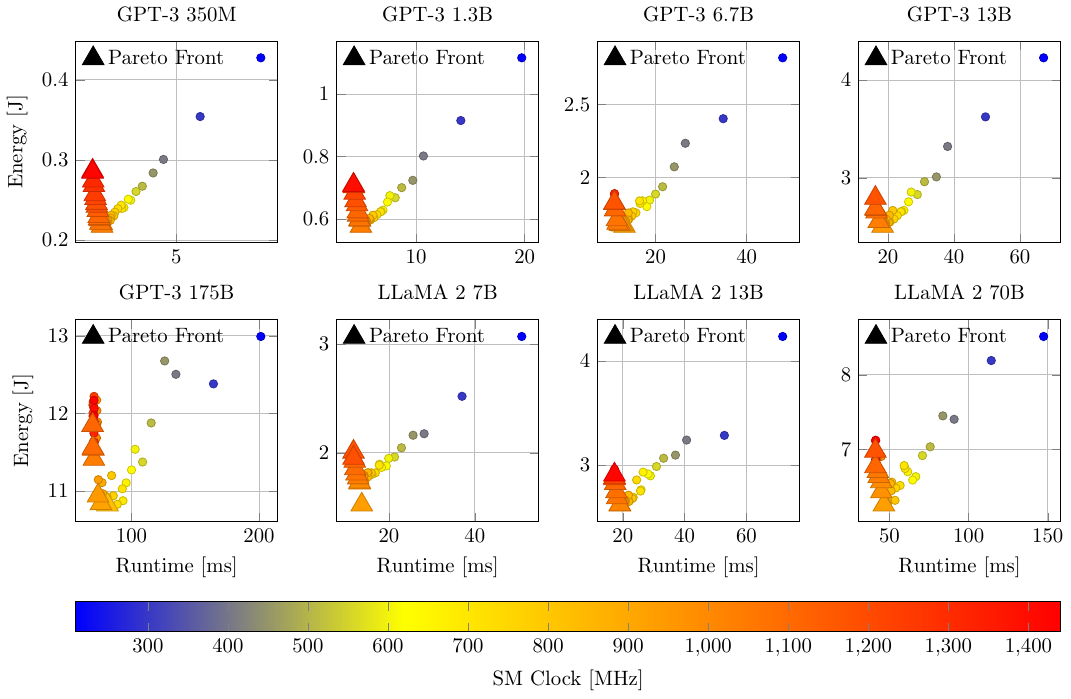}
	\end{center}
	\caption{Energy vs runtime of different decoder layer configurations at
	varying clock speeds. Smaller layers follow a "V"-shape with a sharp minimum
	whereas for larger layers the "V" softens into a "U"-shape. Pareto-optimal points
	are marked by \protect\trianglemark}
	\label{fig:Pareto}
\end{figure}

\begin{table}[htbp]
	\centering
	\caption{Energy savings \(\Delta E\) and runtime increase \(\Delta t\) of the minimum-energy Pareto point relative to the minimum-runtime Pareto point for sequence lengths \(s\) at optimal frequency \(f\)}
	\begin{tabular}{
			l
			c
			c
			c
			c
		}
		\toprule
		{Layer} & 
		{\(s\)} & 
		{\(f\) [\si{\mega\hertz}]} &
		{\(\Delta E\) rel. [\%] \(\uparrow\)} & 
		{\(\Delta t\) rel. [\%] \(\downarrow\)} \\
		\midrule

		\multirow{3}{*}{GPT-3 125M} 
			& 128 & 630 & 5.3 & 1.6 \\
			& 512 & 975 & 30.8 & 23.9 \\
			& 1024 & 1005 & 28.1 & 18.3 \\
		\midrule

		\multirow{3}{*}{GPT-3 350M} 
			& 128 & 885 & 53.9 & 2.3 \\
			& 512 & 1020 & 27.3 & 19.6 \\
			& 1024 & 975 & 24.1 & 17.7 \\
		\midrule

		\multirow{3}{*}{GPT-3 1.3B} 
			& 128 & 975 & 24.5 & 27.4 \\
			& 512 & 1035 & 20.5 & 14.8 \\
			& 1024 & 1035 & 21.0 & 12.8 \\
		\bottomrule

		\multirow{3}{*}{GPT-3 6.7B} 
			& 128 & 1005 & 16.2 & 17.3 \\
			& 512 & 900 & 9.0 & 18.2 \\
			& 1024 & 915 & 9.6 & 11.4 \\
		\bottomrule

		\multirow{3}{*}{GPT-3 13B} 
			& 128 & 990 & 14.6 & 14.9 \\
			& 512 & 945 & 10.8 & 12.7 \\
			& 1024 & 840 & 11.8 & 11.3 \\
		\bottomrule

		\multirow{3}{*}{GPT-3 175B} 
			& 128 & 975 & 13.5 & 11.3 \\
			& 512 & 825 & 9.0 & 15.5 \\
			& 1024 & 510 & 19.9 & 30.7 \\
		\bottomrule

		\multirow{3}{*}{LLaMA 2 7B} 
			& 128 & 1005 & 16.5 & 18.2 \\
			& 512 & 930 & 27.5 & 15.1 \\
			& 1024 & 660 & 20.0 & 44.7 \\
		\bottomrule

		\multirow{3}{*}{LLaMA 2 13B} 
			& 128 & 1005 & 19.0 & 16.5 \\
			& 512 & 1005 & 10.4 & 9.8 \\
			& 1024 & 960 & 16.1 & 13.8 \\
		\bottomrule

		\multirow{3}{*}{LLaMA 2 70B} 
			& 128 & 1005 & 12.7 & 11.6 \\
			& 512 & 930 & 10.8 & 12.3 \\
			& 1024 & 855 & 10.3 & 17.7 \\
		\bottomrule

		\multirow{3}{*}{Mistral 7B} 
			& 128 & 1005 & 16.8 & 18.8 \\
			& 512 & 945 & 13.6 & 15.9 \\
			& 1024 & 930 & 15.3 & 17.3 \\
		\bottomrule

	\end{tabular}
	\label{tab:pareto}
\end{table}

\subsection{Discussing DVFS Granularity}

As shown, there exists a large variance in arithmetic intensity among
individual kernels in a transformer layer. 
Low-intensity kernels obtain relatively little runtime benefit from increasing the SM frequency, while dynamic and clock-distribution power continue to increase. 
In contrast, very low frequencies prolong execution and increase the accumulated contribution of frequency-insensitive and leakage power.
If DVFS control on GPUs was fine-grained enough to operate on the level of individual
kernel launches this could potentially be exploited to decrease energy
consumption by running low intensity kernels at lower clock speeds while
still performing the high-intensity operations at boost clock speeds.

 \section{Feasibility Study: Predicting Runtime, Power, and Energy under DVFS}\label{sec:prediction_model}

In this section we want to demonstrate the feasibility of modeling DVFS
settings for design space exploration. 
By evaluating the model over the available SM-frequency settings, the predicted energy curve can be used to identify a candidate energy-minimizing operating point.
Even though the runtime of a decoder
layer is in the tens to the hundreds of milliseconds it has to be run at least
a few seconds for an accurate power reading on the actual target hardware.
Using a prediction model we can generate a dataset once with hardware in the
loop and then evaluate configurations offline with virtually no overhead. Inference
runs in microseconds on desktop hardware and is parallelizable. Collecting
a representative number of power samples to train takes one to two days.

\begin{figure}[htbp]
	\begin{center}
		\includegraphics[width=\columnwidth]{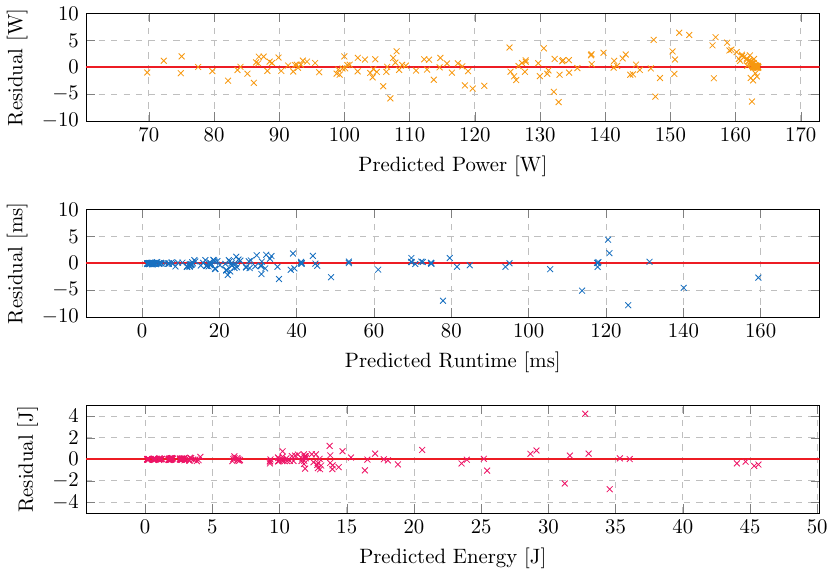}
	\end{center}
	\caption{Residuals for out-of-sample predictions for the power, runtime, and
	energy predictors. None of them show a clear bias. Large runtime and energy
	values appear to be underrepresented. However, the viable configuration range
	is covered well.}
	\label{fig:residuals}
\end{figure}

We use a random forest regressor due to its simplicity and light computational
weight. In principle this can easily be extended to other regression methods if
a specific need arises. A random forest is an ensemble-based method that uses
bootstrap aggregation of decision trees combined with random feature selection
in each node to help with generalization and
stability~\cite{THEODORIDIS2020301,Breiman2001}. We use the
\texttt{scikit-learn}\footnote{\url{https://scikit-learn.org/stable/modules/ensemble.html\#forest}}
implementation in combination with a randomized hyperparameter search and
5-fold cross-validation for fitting. 
To assess the prediction quality of our model we also run out-of-sample testing using both a randomly chosen holdout set and a holdout set which strictly contains previously unseen frequency and
sequence length combinations. 
No $(f,s)$ pair present in this holdout appears in the training data, while other layer parameters may occur in both sets.
Both sets consist of 520 out of 2760 total measurement points that were recorded. 
Additionally, we analyze the predictor residuals, shown in Figure~\ref{fig:residuals}, to avoid systematic bias.

From our measurements we extract the following configuration parameters as input features:
data type,
frequency \(f\),
sequence length \(s\),
model dimension \(d_{\mathrm{model}}\),
number of heads \(n_{\mathrm{heads}}\),
and feedforward dimension \(d_{\mathrm{FFN}}\).
We then train a random forest for the target metrics: runtime, power, and
energy. The out-of-sample prediction accuracies are reported in
Table~\ref{tab:rf_accuracy}.

\begin{table}[htbp]
	\centering
	\caption{Out-of-sample prediction accuracies of our power, runtime, and energy predictors}\label{tab:rf_accuracy}
	\begin{tabular}{lrrrrrr}
		\toprule
		{Holdout} & \multicolumn{3}{c}{Random Selection} & \multicolumn{3}{c}{Unseen $(f,s)$ Pairs} \\
		\cmidrule(lr){2-4} \cmidrule(lr){5-7}
		{Error} & {Power} & {Runtime} & {Energy} & {Power} & {Runtime} & {Energy} \\
		\midrule
		RMSE & \SI{2.1}{\watt} & \SI{3.5}{\milli\second} & \SI{0.5}{\joule} & \SI{2.7}{\watt} & \SI{3.5}{\milli\second} & \SI{0.5}{\joule} \\
		MAPE & 3.6\%           & 3.6\%                   & 3.4\%            & 1.8\%           & 4.2\%                   & 2.9\%            \\
		MAE  & \SI{1.5}{\watt} & \SI{1.1}{\milli\second} & \SI{0.2}{\joule} & \SI{2.0}{\watt} & \SI{1.4}{\milli\second} & \SI{0.2}{\joule} \\
		R²   & 0.9957          & 0.9923                  & 0.9973           & 0.9912          & 0.9901                  & 0.9964           \\
		\bottomrule
	\end{tabular}
\end{table}

In addition to its low computational inference cost, random forests allow
for easy feature importance analysis. This can help compare our intuitions
and expectations with the model. Because our dataset is relatively small, we
use cross-validated permutation importance (CV-PFI)~\cite{Hiromasa2022} to
evaluate the features' influences on the test set prediction.

\begin{figure}[htbp]
	\begin{center}
		\includegraphics[width=\columnwidth]{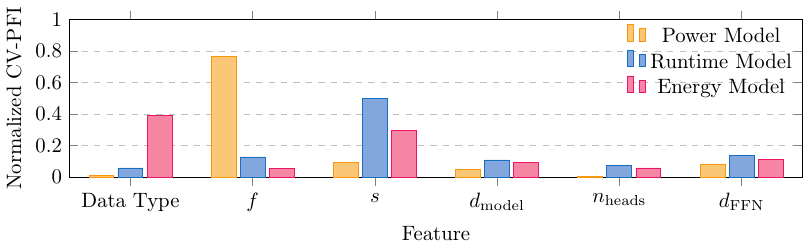}
	\end{center}
	\caption{Cross-validated permutation importance (CV-PFI) of the input
	features (data type, frequency, sequence length, model dimension, number of
	heads, and feedforward dimension) of our power, runtime, and energy
	prediction models. The strongest predictors are data type for energy,
	frequency for power and sequence length for runtime and energy.}
	\label{fig:cvpfi}
\end{figure}

Figure~\ref{fig:cvpfi} shows the CV-PFI score per input feature. The chosen
data type does have a large influence on the energy prediction. Intuitively,
this makes sense. NVIDIA's \texttt{TF32} data type used in Tensor Cores
internally has, despite the name, only
20-bit\footnote{\url{https://blogs.nvidia.com/blog/tensorfloat-32-precision-format/}}.
That is 4 more bits for arithmetic than FP16 and values are stored in global
memory in 32-bit leading to double the byte volume compared to FP16 for the
same number of FLOPs. Frequency being a very strong predictor for power also
aligns with our expectations. Sequence length is the most important feature for
runtime prediction and the second most important for energy prediction. This
again lines up well with our findings in Section~\ref{sec:characterization}.

 \section{Conclusion and Outlook}\label{sec:conclusion}

In this work we have presented an in-depth profiling of the transformer decoder
layer on an NVIDIA A30, highlighting energy inefficiencies driven by low-arithmetic-intensity, memory/latency-dominated element-wise kernels, especially at long sequence lengths.
The energy-minimizing SM clock varies systematically with layer size and sequence length: longer sequences can favor higher frequencies for underutilized small layers, whereas larger configurations tend to shift toward lower energy-optimal frequencies as lower-intensity work becomes more prominent.
We showed that the fastest execution strategy (race-to-completion) is not necessarily optimal for energy:
compared to the fastest configuration, we can save roughly $10-20\%$ device energy at the cost of a similar runtime increase.
Whether an approximate $10-20\%$ latency increase is acceptable depends on the application's SLO, but our Pareto fronts make this trade-off explicit and measurable.

Additionally we have tested the feasibility of a simple prediction model that,
given profiling data from the target hardware, supports offline design-space exploration; strengthening extrapolation to unseen settings remains future work.

Our study is limited to one GPU, SM-clock DVFS with fixed HBM frequency, and device-level power measurements on microbenchmarked layers.
Future work includes multi-platform validation, joint core/memory DVFS exploration, end-to-end training/inference evaluation, and system-level power measurement using specialized measurement hardware to capture non-GPU components like CPUs, interconnection networks, and storage devices.
With this hardware-agnostic measurement setup we will also be able to test and
compare different GPU vendors and more specialized accelerators like
Tenstorrent\footnote{\url{https://tenstorrent.com/}} devices.

Our results suggest that “race-to-completion” is an incomplete default for transformer inference/training primitives: the energy-optimal operating point can lie at moderate SM clocks and shifts systematically with layer shape and sequence length. 
These observations motivate future DVFS-aware LLM runtimes that select clocks per layer or execution phase; extending the approach to the qualitatively different autoregressive-decode regime is an important next step.

\bibliographystyle{IEEEtran}

\end{document}